\UseRawInputEncoding
\documentclass[10pt,twocolumn,letterpaper]{article}

\usepackage[pagenumbers]{cvpr} % To force page numbers, e.g. for an arXiv version

\usepackage{url}
\usepackage{booktabs}
\usepackage{graphicx}
\usepackage{tabularx}
\usepackage{bigfoot}
\usepackage{fvextra}
\usepackage{xspace}
\makeatletter
\newcommand\blfootnote[1]{%
  \begingroup
  \renewcommand\thefootnote{}%
  \footnote{#1}%
  \addtocounter{footnote}{-1}%
  \endgroup
}
\makeatother

\DefineVerbatimEnvironment{toolcode}{Verbatim}{
    fontsize=\scriptsize,
    breaklines=true,
    breakanywhere=true
}
\newcommand{\method}{\texttt{camroll-agent}\xspace}

\definecolor{cvprblue}{rgb}{0.21,0.49,0.74}
\usepackage[pagebackref,breaklinks,colorlinks,allcolors=cvprblue]{hyperref}

\def\confName{CVPR}
\def\confYear{2027}

\title{Learning to Reason over Long-Horizon Personal Visual Data}

\author{
Thao Nguyen$^{1, \bigstar}$
\hspace{4mm}Viet Nguyen$^{2, \bigstar}$
\\
\hspace{4mm}Krishna Kumar Singh$^{4}$
\hspace{4mm}Eli Shechtman$^{4}$
\hspace{4mm}Alexei A. Efros$^{3}$
\hspace{4mm}Yong Jae Lee$^{1, 4, \P}$
\hspace{4mm}Yuheng Li$^{4, \P}$\\
$^{1}$University of Wisconsin--Madison
\hspace{5mm}$^{2}$Johns Hopkins University\\
\hspace{5mm}$^{3}$University of California, Berkeley
\hspace{5mm}$^{4}$Adobe Research
\\
{\small \url{https://thaoshibe.github.io/multimodal-personal-agent/}}
}

\makeatletter
\let\@oldmaketitle\@maketitle
\renewcommand{\@maketitle}{%
  \@oldmaketitle
  \vspace{-6mm}
  \centering

  \includegraphics[width=1\linewidth,page=1]{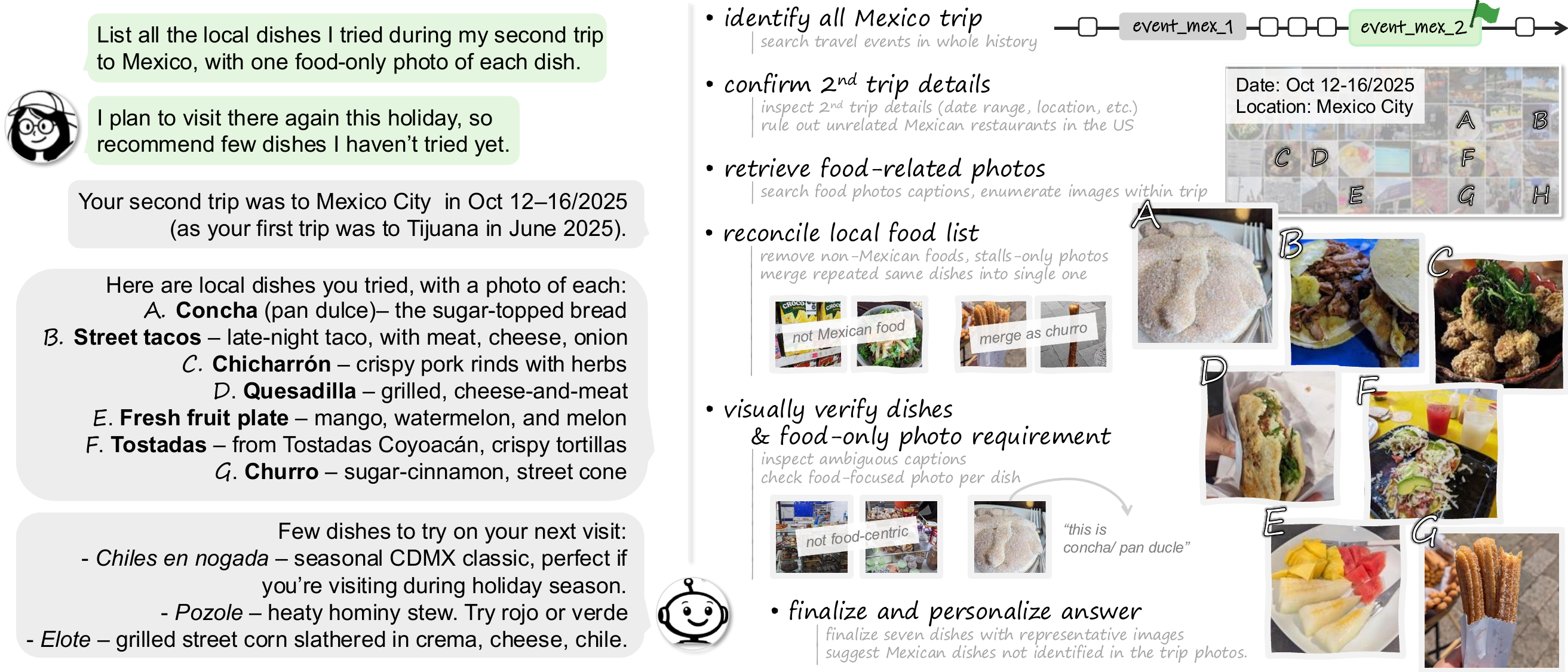}
  \vspace{-4mm}
  \captionof{figure}{
    \textbf{Personal AI agents must efficiently work with users' multimodal data} (e.g., photos).
    Left: User queries can require long-horizon reasoning, retrieval, and consolidation (e.g., locating the ``second trip'', verifying food-only photos).
    Right: Our agent navigates across modalities: it first retrieves relevant images through textual memory, then inspects raw images only when necessary.
    }
  \label{fig:feature-graphic}
  \vspace{5mm}
}
\makeatother
\begin{document}
\maketitle

\begin{abstract}
% Personal AI agents increasingly remember users' conversations, yet much of a
% person's history is visual: photos and screenshots accumulated on mobile devices.
% Answering questions over such histories requires finding relevant evidence and
% deciding when textual memory suffices and when visual inspection is needed.  We present
% \method, a trainable agent for question answering over personal photo histories.
% The agent searches a hierarchy of summaries, image captions, and source images.
% To learn this evidence-acquisition policy, we introduce a modality-aware GRPO
% objective that relates textual and visual evidence use to answer quality when
% reweighting question groups.  To train and evaluate the agent, we build a benchmark
% of 167,286 images from 213 people and 17,040 independently validated
% question--answer pairs guided by user-elicited needs.  On this benchmark, the trained Qwen3.8-27B agent
% performs on par with proprietary models including Gemini 3.7 Flash, Claude Opus 5, and GPT-5.6-sol.
Personal AI agents are gaining popularity, aiming to understand users' context and then act on their behalf, primarily through text-based interactions with users.
Yet much of users' data and insights is multimodal, accumulated over years across their smart devices (e.g., photos, screenshots, videos, and slides). As a result, many user requests may involve reasoning over long-horizon multimodal personal data.
In this paper, we study the setting where agents need to answer questions grounded in long personal photo histories. We first build a benchmark of 167,286 images from 213 people and 17,040 independently validated question--answer pairs guided by user-elicited needs. This benchmark reveals that long-horizon visual understanding is costly, and that the key to an effective personal AI agent is knowing how to find relevant evidence and decide when to escalate from textual memory to visual inspection.
Motivated by these insights, we present \method, a trainable agent for question answering over personal photo histories. Our \method  searches a hierarchy of summaries, image captions, and source images. To learn this evidence-acquisition policy, we introduce a modality-aware GRPO objective that relates textual and visual evidence use to answer quality while reweighting question groups. Our trained agent, using Qwen3.8-27B, performs on par with proprietary models, including Gemini 3.7 Flash, Claude Opus 5, and GPT 5.6 Sol.
\blfootnote{$\bigstar$: equal contributions; $\P$: equal advising}
\end{abstract}

\section{Introduction}

Personal AI agents are moving beyond one-off conversations toward persistent, personalized assistance grounded in a person's history. OpenAI's ChatGPT uses memory to personalize responses, while its newly introduced dots are always-on agents that learn users' preferences and work toward their goals. Similarly, Google's Gemini Personal Intelligence draws on connected Google Photos, while Meta's Muse brings personal AI agents to everyday mobile interactions \cite{openai_chatgpt_memory,openai_dots,google_gemini_nano_banana,meta_muse_agent}. These developments point toward a future in which personal AI agents increasingly rely on rich, long-term personal context. Yet this context extends beyond conversational text: people's lives are also documented through years of visual data (e.g., photos). With users' permission, these data could serve as persistent visual memories for personal AI agents, rather than remaining collections of isolated images shared one at a time.

% Personal photo libraries capture meals, travel, relationships, documents,
% purchases, and everyday routines over months or years.  Yet unlike conversations,
% these visual histories do not form explicit narratives: observations are
% irregularly sampled, context is often implicit, and evidence for a single answer
% may be scattered across distant photographs.  Consider the request in
% Fig.~\ref{fig:feature-graphic}: a user asks for every local dish they tried on their
% \emph{second} trip to Mexico, with one food-only photo of each.  Placing the entire
% album in a multimodal model's context is neither reliable nor scalable: long-context
% models can miss evidence as context grows~\cite{liu-etal-2024-lost,Du2025}, while
% supporting many images does not guarantee reliable retrieval or cross-image reasoning
% \cite{visual-in-haystack}.  Captioning every image and searching over text is
% affordable but lossy: captions can locate the right trip among years of events, yet
% only visual inspection can confirm that an ambiguously captioned pastry is a
% \emph{concha} or that a photo shows the dish alone.  An assistant must therefore
% decide not only \emph{what} to retrieve, but also \emph{whether textual evidence is
% sufficient or visual inspection is needed}.
Personal photo libraries capture many information: meals, travels, relationships, documents, purchases, everyday moments, etc. However, unlike text conversations, these visual histories do not come with explicit narratives. Photos are captured irregularly, their context is often implicit, and evidence needed to answer a single question may be scattered across photographs taken many days or years apart. Consider the request in Fig.~\ref{fig:feature-graphic}: a user asks for all local dish they tried on their second trip to Mexico, and one food-only photo of each dish.
% \yh{i feel maybe add 'a naive way is' at the begining to give reader mindset feeling: 'i am going to talk a very simple way'. because most people won't even think about this is a approach, too stupid, no one do this}
% A naive approach of placing the entire photo library into a multimodal model's context is neither reliable nor scalable.
A naive approach would be to place the entire photo library into a multimodal model's context, but this is neither reliable nor scalable.
% Simply placing the entire photo library into a multimodal model's context is neither reliable nor scalable.
Long-context models can miss relevant evidence as the context grows~\cite{liu-etal-2024-lost,Du2025}, and supporting many images does not necessarily enable reliable retrieval or reasoning across them~\cite{visual-in-haystack}.
An alternative is to caption every image and search over the resulting text. While this is more affordable and can help locate the relevant trip among years of photos, captions are inherently lossy: visual inspection may still be needed to distinguish ambiguously captions (e.g., name of exact pastry as \emph{concha}). Thus, effective personal AI agent must decide not only \emph{what} to retrieve, but also \emph{when} textual evidence is sufficient and \emph{when} visual inspection is necessary.

% \kr{I feel we should talk about agent before benchmark, otherwise it give impression that it's more of benchmark paper which means lot of analysis need to be done on benchmark itself. Its easier story to sell as memory and agentic paper and benchmark is to to train and verify that agent. Also, we should tie intro with teaser figure}
% We present \method, an agent that makes this decision explicitly.  It treats a photo
% library as a hierarchical personal visual memory: summaries sit above per-image
% captions, which link to source images.  With five tools, it alternates
% retrieval over textual memory, selective inspection of source images through a
% vision-language tool, and reasoning over multiple turns.  In
% Fig.~\ref{fig:feature-graphic}, it finds the second trip via event summaries,
% lists food photos from captions, and inspects only images with ambiguous
% captions.
We present \method, an agent that explicitly makes this decision. It organizes a photo library into a hierarchical personal visual memory, where event summaries provide high-level context, per-image captions support retrieval, and source images remain available for visual inspection. Using five tools, the agent searches over textual memory, selectively inspects source images when needed, and reasons across multiple steps to answer user queries. In Fig.~\ref{fig:feature-graphic}, for example, it first identifies the user's second trip to Mexico from event summaries, retrieves candidate food photos through their captions, and inspects only the images whose captions are insufficient to identify the dish or verify that the photo meets user's requirements (e.g., food-only).
% Whether visual inspection is needed depends on the question, so we learn this
% evidence-acquisition policy rather than fixing it by rule.  We extend group-relative
% optimization with an evidence-use score that accounts for textual memory access and
% source-image inspection.  The objective increases a group's learning signal only when higher-reward
% trajectories have higher evidence-use scores; it therefore conditions learning on the
% relationship between evidence use and answer quality without assigning a standalone
% bonus for visual calls.
% Whether visual inspection is necessary depends on the question, so rather than defining a fixed rule, we learn an evidence-acquisition policy. To this end, we extend group-relative optimization with an evidence-use score that accounts for both textual memory access and source-image inspection. Our objective strengthens the learning signal within a group when higher-reward trajectories also demonstrate more effective evidence use. In this way, the policy learns to acquire evidence based on its relationship with answer quality, rather than receiving a standalone bonus for making visual inspection calls.
Whether visual inspection is necessary depends on the question, so rather than defining a fixed rule, we learn an evidence-acquisition policy. However, learning such a policy requires distinguishing between different forms of evidence acquisition: accessing textual memory is relatively inexpensive, while inspecting source images incurs additional visual processing cost and should be reserved for cases where textual evidence is insufficient. Standard GRPO~\cite{deepseekmath} optimizes answer rewards without explicitly accounting for this distinction in evidence use. To address this, we extend GRPO with a modality-aware evidence-use objective that accounts for both textual memory access and source-image inspection. Our objective strengthens the learning signal within a group when higher-reward trajectories also demonstrate more effective evidence use. In this way, the policy learns to acquire evidence based on its relationship with answer quality, rather than receiving a standalone bonus for making visual inspection calls.

% Training and evaluating such a policy requires longitudinal photo histories with
% realistic questions and explicit evidence requirements.  Long-term agent-memory
% benchmarks primarily use textual, often simulated multi-session conversations
% \cite{memorybank,locomo,perltqa,wu2024longmemeval,personamem,cupid}.  Recent personal
% visual-memory datasets use authentic albums or captured media, but differ in whether
% they study retrieval or question answering, whether queries arise from real user
% needs, and whether answers and evidence are independently validated
% \cite{photobench,deepimagesearch,atm,memoryqa,omniquery,camroll}.  We therefore
% build a benchmark from 213 people's photo libraries, separating \emph{need
% elicitation} from \emph{benchmark annotation}: participants describe what they would
% genuinely ask of a photo-aware AI assistant, while trained annotators construct
% answerable instances over the collected albums.  Annotators study each album at daily,
% event, monthly, annual, entity, and relationship levels before writing questions.  A
% second annotator then answers each question from the original album without seeing the
% proposed answer or evidence, filtering questions that depend on unsupported
% assumptions.  On this benchmark, modality-aware training improves both answer quality
% and modality-selection F1 over standard GRPO.

Training and evaluating such a policy requires longitudinal photo histories paired with realistic user questions and verifiable evidence. Existing long-term agent-memory benchmarks primarily focus on textual, often simulated, multi-session conversations \cite{memorybank,locomo,perltqa,wu2024longmemeval,personamem,cupid}. Recent personal visual-memory datasets use authentic photo albums or captured media, but vary in their focus on retrieval versus question answering, whether queries reflect actual user needs, and how answers and supporting evidence are validated \cite{photobench,deepimagesearch,atm,memoryqa,omniquery,camroll}. To address these gaps, we build a benchmark from the photo libraries of 213 people. We separate \emph{need elicitation} from \emph{benchmark annotation}: participants describe what they would genuinely ask a photo collection-grounded personal AI agents, while trained annotators construct answerable questions grounded in the collected albums. Before writing questions, annotators study each album at multiple levels, including daily activities, events, months, years, entities, and relationships. A second annotator independently answers each question using the original album, without seeing the proposed answer or supporting evidence, allowing us to filter questions that rely on unsupported assumptions. On this benchmark, modality-aware training improves both answer quality and modality-selection F1 over standard GRPO.

% \thao{restructure so we talk about data first, then benchmark?}
In short, our contributions are:
\begin{itemize}
    \item A longitudinal personal visual-memory benchmark with 167,286 images
    from 213 people and 17,040 independently validated question--answer pairs,
    derived from 1,008 user-elicited information needs, for training and
    evaluating evidence-acquisition policies.
    \item A hierarchical personal visual memory that organizes photos into event summaries, image captions, and raw images; together with \texttt{camroll-agent} that navigates this memory through five tools to retrieve
    relevant information and selectively inspect visual evidence.
    \item A modality-aware group-relative optimization objective that learns
    question-dependent evidence-acquisition policies, balancing textual memory
    access and visual inspection without encouraging unnecessary image calls.
    % \yh{this seems a major issue: we did not talk about modality aware grpo in the intro?}
\end{itemize}

\section{Related Work}

\textbf{Long-Term Memory for Language Agents}. Long-term memory systems enable language agents to retrieve and reason over information that cannot remain in the immediate context. Existing benchmarks study capabilities such as long-range recall, temporal reasoning, knowledge updates, and personalized response generation \cite{memorybank,locomo,perltqa,wu2024longmemeval,personamem,cupid}. Other work develops compact or structured external memories for more efficient retrieval \cite{lightmem,memos,mem0,simplemem,hipporag2}.

These benchmarks and systems establish the importance of long-range retrieval and memory organization, but most operate on textual interaction histories.  Even when images appear in a simulated dialogue, the historical substrate remains a generated conversation rather than an authentic, independently evolving photo collection.  Our setting instead treats personal visual histories as memory: evidence is sparse, its relevance is user-specific, and important facts may never have been verbalized.

\textbf{Personal Visual Memory and Photo Understanding}. Visual question answering traditionally operates on a single image or a small curated image set, while recent long-context multimodal benchmarks study retrieval and reasoning over larger visual collections \cite{vqa,visual-in-haystack}. Personal photo collections further introduce longitudinal structure, recurring entities, and user-specific context \cite{Wang2017RecognizingAC,yfcc100m}.

Recent work has begun to study this setting from several perspectives. PhotoBench and DeepImageSearch focus on personalized or context-aware retrieval from visual histories \cite{photobench,deepimagesearch}; MemoryQA and ATM-Bench study question answering over multimodal or personalized memories \cite{memoryqa,atm}; and OmniQuery investigates information needs over captured multimodal memories \cite{omniquery}. The original CamRoll benchmark introduced camera-roll question answering with a hierarchical memory agent over 50 users, 31,476 images, and 2,500 questions \cite{camroll}.

Our work extends this direction along four dimensions: dataset scale, user-need-driven question construction, independent evidence validation, and learnable modality-aware evidence acquisition. It is also complementary to parametric personalization methods that adapt multimodal models to user-specific
people, objects, or concepts~\cite{nguyen2024yollava,alaluf2024myvlm,yochameleon,
PersonaVLM,nguyen2026personalvisualmemoryexplicit}. Rather than encoding episodic facts into model parameters, we treat evolving visual histories as external memory.

\textbf{Agentic Retrieval and Reinforcement Learning}. Retrieval-augmented agents can adaptively decide when and what to retrieve rather than operating on a fixed context. ReAct interleaves reasoning with external actions, while Self-RAG learns when to retrieve and critique supporting evidence \cite{ReAct,selfrag}. Our setting adds
an additional decision: whether retrieved text suffices or source images must be inspected. Summaries and image captions provide textual memory at different granularities, while source images expose visual details that may be unavailable in either textual representation.

We train this evidence-acquisition policy using group-relative optimization. GRPO estimates relative advantages from multiple trajectories for the same input without a separate value model \cite{deepseekmath}. We exploit this group structure to relate textual and visual evidence use to answer quality for the same personal-memory question. A modality-aware evidence-use score accounts for textual memory access and source-image inspection. Unlike a fixed reward or penalty on visual tool use, our objective increases the learning signal only when higher-reward trajectories have higher evidence-use scores within the group. Training is implemented with the VERL/HybridFlow framework \cite{hybridflow}.

\section{Benchmark Construction}
\label{sec:benchmark}

% \subsection{Longitudinal Photo Histories}
% We assemble authentic photo histories from 213 individuals, containing 167,286 images
% in total.  A history contains 473--1,378 images (785 mean; 787 median), spans
% 0.8--13.3 years, and collectively covers dates from 1999 to 2026 by multiple devices (e.g., mobile phones, digital camera).  Contributors range
% from 18 to 50 years old and include a wide range of professional (e.g., tudents, healthcare and service workers,
% creators, managers, and technology professionals, etc. The scale is large enough to
% require memory navigation rather than exhaustive per-query visual encoding, while
% preserving the longitudinal structure of each person's life.

% \subsection{Longitudinal Photo Histories}
\subsection{Longitudinal Photo Collection}
We assemble authentic photo histories from 213 individuals, containing 167,286 images
in total. Each history contains 473--1,378 images (785 mean; 787 median), spans
0.8--13.3 years, and collectively covers dates from 1999 to 2026 across multiple
devices (e.g., mobile phones, digital cameras). Contributors range from 18 to 50 years old and represent a wide range of professions (e.g., students, healthcare service workers, content creators, managers, and technology professionals). The scale is large enough to require memory navigation rather than exhaustive per-query visual encoding (e.g., simple semantic search), while preserving the longitudinal structure of each person's life.

% \subsection{User Needs and Annotator Familiarization}
\subsection{Real User Needs and Annotator Familiarization}
Album owners would provide the most natural queries, but producing dense, grounded
answers and exhaustive evidence sets is labor-intensive.  We therefore decouple the
distribution of \emph{what people want to ask} from the process of constructing
verifiable examples.  We surveyed 103 participants worldwide and asked what they
would want an assistant with access to their personal photos to do.  Twenty
participants continued for more than one month, allowing needs to emerge beyond a
single brainstorming session.  This study yielded 1,008 questions.
We use the distribution of these user needs and the core capabilities they require
to guide benchmark annotation.

The survey defines what people want to ask, but third-party annotators initially lack
the context an album owner accumulates over time.  Writing questions immediately
would favor salient single-image facts.  Before authoring QA pairs, annotators
reconstruct each history at multiple scales.  For every day with at least five
images they write a daily diary; they then identify longer events and their date
boundaries and consolidate observations into monthly and annual summaries.  This
process gives annotators a longitudinal account before they formulate questions.

Annotators also construct an entity-level model of the album.  They identify at least
20 recurring possessions, separate personal items from incidental look-alikes,
identify recurring people and likely relationships, and distinguish recurring
personal environments such as different homes.  Each judgment includes an evidence
trail across images, such as repeated appearance over time, consistent co-occurrence,
or placement in a personal environment.  These artifacts are used for familiarization
and grounding; they are not benchmark questions.
% \kr{Can we provide some actual example of above data, that will make it easier to visualize what's happening}

% \subsection{Question Authoring and Validation}
% After familiarization, annotators author questions guided by the elicited user
% needs and record an answer together with its supporting image set.
% This design encourages long-range temporal reasoning, cross-image aggregation, and
% personalized questions about recurring events, relationships, objects, and places.

% Familiarity can also cause an annotator to fill gaps with a plausible but visually
% unsupported story.  We therefore require blind cross-validation.  A second annotator
% receives only the question and original album---not the proposed answer,
% familiarization artifacts, or evidence selection---and independently recovers the
% answer and supporting images.  Disagreements and insufficiently grounded instances
% are revised, adjudicated, or removed.  The resulting benchmark contains 17,040
% question--answer pairs whose evidence is recoverable from the visual record.

% \subsection{Question Authoring and Validation}
\subsection{Question-Answer Annotation and Validation}
After familiarization, annotators create questions (guided by the elicited real user needs), a ground-truth answer, and its supporting image set (whenever possible).
This design encourages long-range temporal reasoning, cross-image aggregation, and personalized questions about recurring events, relationships, objects, and places.

Annotator familiarity can sometimes lead to plausible but visually unsupported assumptions (e.g., inferring relationships, over-personalized events or preferences). We therefore require
blind cross-validation: a second annotator receives only the question and the original photo album---without the proposed answer, familiarization artifacts, or selected evidence---and independently identifies the answer and supporting images. Disagreements and insufficiently grounded instances are revised, adjudicated, or removed. After this step, the final benchmark contains 17,040 question--answer pairs whose evidence is recoverable from the visual record. We split the data into training and test sets by user to support subsequent training and evaluation.

% Each question is either \emph{semantic}, concerning
% the person rather than a specific moment (``What kind of pet do I tend to like?''), or
% \emph{episodic}, grounded in a specific past event (``When did I visit Punta Sur Eco
% Beach Park in Cozumel?'').  Annotators further mark episodic questions as
% \emph{visual-detail} when the answer depends on fine-grained appearance, such as color,
% shape, count, or visible text, that captions may not preserve (``What color helmet was
% my daughter wearing at her first horse-riding lesson?''). \yh{i suggest to delete this paragraph, because we never talked about this information. also for visual vs non-visual, i talked it in a different way (only for test set) in sec6.3. please read that sub-sec to make things aligned in the paper}

% For the experiments below, policy training uses 7,650 questions from 153 photo
% histories, with 50 questions per history.  The diagnostic and evaluation set contains
% 3,000 questions from 60 photo histories, also with 50 questions per user.  Of these, 600 are
% semantic and 2,400 are episodic; among the episodic questions, 681 are visual-detail
% and 1,719 are not.
% \yh{same for here: maybe not need to talk data details (visual vs non-visual). also the data number does not match:  7650+3000 !=17040. please check all those data details throughout the paper. i did not read your blog, maybe you want to check that as well}

% \yh{generally since the main story is modaltiy-aware, then please dont mention other unnecessary details about data}

% \section{Personal Visual Memory and Agent}
\section{Personal Visual Memory and Agent Setup}
\label{sec:memory-agent}

For a user $u$, let their personal visual history be a temporally ordered collection
$\mathcal{V}_u=\{(x_j,t_j)\}_{j=1}^{N_u}$, where $x_j$ is an image and $t_j$ is its
timestamp.  Given a natural-language question $q$, the system must produce an answer
$a$ grounded in a subset of the collection.  The relevant evidence can be
heterogeneous: a short overview of related images may establish \emph{when} something
happened, a description of an individual image may identify \emph{what} was depicted,
and the original pixels may be needed to read text or resolve details such as color,
count, and pose.

We model answering as a multi-turn trajectory
$\tau=(q,a_1,o_1,\ldots,a_T,o_T,a)$, where $a_t$ is a reasoning-and-action decision and
$o_t$ is the observation returned by a memory tool.  The agent must jointly solve
three problems: localize relevant evidence in a long history, decide whether to rely
on textual memory or request visual inspection, and synthesize a grounded answer.  This formulation makes tool choice
part of the learned policy instead of treating retrieval as a fixed preprocessing
step.

% \subsection{Hierarchical Personal Visual Memory}
\subsection{Hierarchical Visual Memory Construction}

Checking all source images for every query would repeatedly pay the highest
cost.  We instead organize memory into three levels that mirror the three kinds of
evidence above: summaries and image captions form textual memory at different
granularities, while on-demand access to source images provides visual evidence.
Further levels would not add a new type of evidence: finer or coarser temporal
summaries regroup the same textual memory, while sub-image details are resolved by
inspecting the source image itself.  The three levels are thus ordered by both cost
and fidelity, and the agent learns when textual memory suffices and when visual
inspection is needed, without a fixed retrieval order.
% \kr{Maybe motivate little more why you choose only these 3 hierarchy}

We first generate concise and detailed captions for images in chronological order
using Gemini 2.5 Flash.
To construct the summary layer, we borrow the memory-extraction idea of
Mem0~\cite{mem0}: the same model, used zero-shot, distills salient information from the recent
captions and the existing summary, updating the latter as the visual history grows.
This adapts text-based memory extraction to captioned images rather than treating
summary construction as a new learned component.  Summaries and captions retain links
to their source images so that the agent can request visual inspection when needed.

\begin{figure*}[t]
    \centering
    \includegraphics[width=\textwidth]{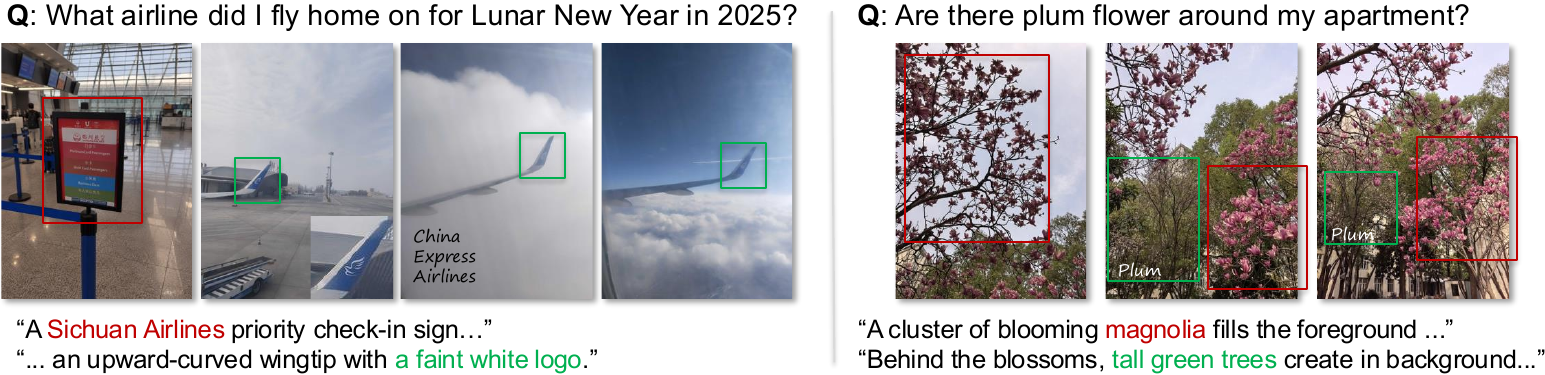}
    \caption{Two examples motivating modality-aware evidence acquisition.
    Captions describe prominent content but may leave question-relevant details
    unresolved: an unnamed wingtip emblem (left) and less prominent blossoms
    (right).  Caption excerpts are abridged; boxes mark details for
    question-specific visual inspection.
    % \thao{change to China Express Airlines}
    }
    \label{fig:modality-motivation}
\end{figure*}

% \subsection{Modality-Aware Agent and Memory Tools}
\subsection{Modality-Aware Agent and Tool Design}
\label{subsec:agent_detail}
We design five tools that provide access to textual memory and source images, as summarized in
\cref{tab:tools}.

% \begin{table}[t]
% \centering
% \small
% \caption{Memory operations available to the agent.  The first four operate on
% textual memory; \texttt{ViewImage} requests inspection of source images.}
% \begin{tabularx}{\linewidth}{@{}l>{\raggedright\arraybackslash}X@{}}
% \toprule
% Tool & Role \\
% \midrule
% \texttt{SearchText} & Dense semantic search over summaries and/or image captions. \\
% \texttt{GrepText} & Lexical search for exact names, places, brands, and phrases. \\
% \texttt{List} & Enumerate summaries or images within a specified time interval. \\
% \texttt{ReadText} & Expand one summary or captions into its full textual record. \\
% \texttt{ViewImage} & Send up to six selected source images and a question-specific prompt to a model for joint analysis. \\
% \bottomrule
% \end{tabularx}
% \label{tab:tools}
% \end{table}
\begin{table}[t]
\centering
\caption{\textbf{Memory Operations.}
Tools available to the agent. The first four operate on
textual memory; \texttt{ViewImage} requests inspection of source images.
}
\label{tab:tools}

\setlength{\tabcolsep}{4pt}
\small

\begin{tabular}{l p{0.68\columnwidth}}
\toprule
\textbf{Tool} & \textbf{Role} \\
\midrule

\texttt{SearchText}
& Dense semantic search over summaries and/or image captions. \\

\texttt{GrepText}
& Lexical search for exact names, places, brands, and phrases. \\

\texttt{List}
& Enumerate summaries or images within a specified time interval. \\

\texttt{ReadText}
& Expand one summary or captions into its full textual record. \\

\texttt{ViewImage}
& Send up to six selected source images and a question-specific prompt to a vision model for detailed analysis. \\

\bottomrule
\end{tabular}

\end{table}

To support \texttt{SearchText} and \texttt{GrepText}, we index summaries and captions
both semantically with embedding vectors and lexically with SQLite/FTS5 and BM25.
\texttt{List} complements text search by enumerating summaries or images within a
specified time interval.  Retrieval returns compact previews; \texttt{ReadText}
expands selected records, while source pixels are accessed only through
\texttt{ViewImage}.

The agent follows a ReAct-style reasoning-and-acting loop~\cite{ReAct}.
% budget of 25 assistant turns and up to eight parallel tool calls per turn.
It inspects tool observations to decide whether to continue searching or answer.
Failed or empty tool calls are returned as observations to support recovery.

\section{Modality-Aware Policy Learning}
\label{sec:modality-objective}

Image captions can provide a compact textual representation for efficient retrieval, but
they are generated without knowing which details a future question will require
and may contain errors due to imperfect visual recognition. For example, Fig. \ref{fig:modality-motivation} illustrates how reliance on captions can lead to misleading or incomplete evidence.  In the airline example (left), a photograph of a nearby Sichuan Airlines check-in sign does not establish which airline the user actually flew. The later in-flight photographs show the wingtip emblem of China Express Airlines, but their captions leave the emblem unnamed.  An agent retrieving only the first caption could therefore incorrectly identify Sichuan Airlines as the carrier.  In the flower example (right), the captions emphasize prominent foreground magnolias while omitting less salient blossoms in the background. Those omitted
details are relevant to determining whether plum trees are present and can be examined through question-directed visual inspection. Thus, captions that
prioritize salient scene content should not be treated as a complete account of the evidence needed for a specific question.

These examples motivate learning when to rely on textual memory and when to invoke
\texttt{ViewImage}, rather than always using either modality.  We train this policy
with a group-relative objective that relates evidence use to answer quality, not
with a fixed bonus for visual calls.  The quantitative analysis in
\cref{subsec:modality-analysis} examines how modality use and its association with
answer quality vary across question types.

\subsection{Quantifying Textual and Visual Evidence Use}
We quantify how a trajectory uses textual memory and visual inspection with a
\emph{modality-aware evidence-use score}.  For trajectory $i$, we encode the evidence
successfully returned by tool call $t$ as $m_{it}\in\{0,1,2\}$: 0 for summary text,
1 for image captions, and 2 for source-image inspection.  Summaries and captions provide textual evidence at different
granularities, while source-image inspection acquires visual evidence. Failed, rejected, unknown, and empty calls
are removed from calculation.  For a trajectory with $T_i$ tool
calls, the mean evidence-use score is
\begin{equation}
    \bar m_i=\frac{1}{T_i}\sum_{t=1}^{T_i}m_{it}.
\end{equation}
This score summarizes the agent’s evidence-use pattern, while the task reward measures answer quality.

\begin{table*}[t]
\centering
\caption{\textbf{Quantitative Results.}
Comparison of proprietary coding agents, closed-source models,
and open-source models across agent harnesses and data backends.
We report average token usage and task performance (higher is better).
Tokens are averaged per question and combine text tokens with
visual tokens scaled by 0.4.
For each Qwen model, colored italic values in parentheses indicate
absolute score improvements over the base policy
(green: improvement).
\textbf{Bold} indicates the best overall score.
}
\label{tab:main_results}

\setlength{\tabcolsep}{4pt}
\small

\resizebox{0.82\textwidth}{!}{%
\begin{tabular}{l l l r l}
\toprule
% \multicolumn{3}{c}{\textbf{Agent Configuration}}
% & \multicolumn{2}{c}{\textbf{Performance}} \\
% \cmidrule(lr){1-3}
% \cmidrule(lr){4-5}
\textbf{LLM Model}
& \textbf{Harness}
& \textbf{Data Backend}
& \textbf{Tokens} $\downarrow$
& \textbf{Score} $\uparrow$ \\
\midrule

% \multicolumn{5}{l}{\textbf{\textit{Proprietary Coding Agents}}} \\
\multicolumn{5}{l}{\quad\textbf{\textit{Proprietary models + Proprietary coding agents harness}}} \\
\midrule
GPT-6.1-sol
& Copilot
& Linux File System
& 385.0k & \textbf{4.66} \\

Opus 5.0
& Claude Code
& Linux File System
& 268.0k & 4.12 \\

\midrule
\multicolumn{5}{l}{\quad\textbf{\textit{Proprietary models + \texttt{camroll} harness}}} \\
\midrule

Claude Opus 4.8
& \texttt{camroll}
& Hierarchical (SQLite)
& 16.7k & 5.17 \\

Claude Opus 5
& \texttt{camroll}
& Hierarchical (SQLite)
& 20.0k & 5.98 \\

Gemini-3.5-Flash
& \texttt{camroll}
& Hierarchical (SQLite)
& 49.5k & 5.81 \\

Gemini-3.7-Flash
& \texttt{camroll}
& Hierarchical (SQLite)
& 48.2k & \textbf{6.08} \\

GPT-5.5
& \texttt{camroll}
& Hierarchical (SQLite)
& 20.0k & 5.60 \\

GPT-5.6-sol
& \texttt{camroll}
& Hierarchical (SQLite)
& 26.6k & 5.92 \\

\midrule
\multicolumn{5}{l}{\textbf{\textit{Open-source models + \texttt{camroll} harness}}} \\

\midrule
Qwen3.5-4B (base policy)
& \texttt{camroll}
& Hierarchical (SQLite)
& 16.9k & 3.90 \\

\quad \quad + Naive GRPO
& \texttt{camroll}
& Hierarchical (SQLite)
& 24.3k
& 4.68\,\textcolor{green!50!black}{\scriptsize\textit{(+0.78)}} \\

\quad \quad + Modality-aware GRPO (Ours)
& \texttt{camroll}
& Hierarchical (SQLite)
& 26.0k
& \textbf{4.99}\,\textcolor{green!50!black}{\scriptsize\textit{(+1.09)}} \\

\midrule
Qwen3.5-9B (base policy)
& \texttt{camroll}
& Hierarchical (SQLite)
& 20.0k & 4.44 \\

\quad \quad + Naive GRPO
& \texttt{camroll}
& Hierarchical (SQLite)
& 34.2k
& 5.08\,\textcolor{green!50!black}{\scriptsize\textit{(+0.64)}} \\

\quad \quad + Modality-aware GRPO (Ours)
& \texttt{camroll}
& Hierarchical (SQLite)
& 35.8k
& \textbf{5.22}\,\textcolor{green!50!black}{\scriptsize\textit{(+0.78)}} \\

\midrule
Qwen3.8-27B (base policy)
& \texttt{camroll}
& Hierarchical (SQLite)
& 20.7k & 5.42 \\

\quad \quad + Naive GRPO
& \texttt{camroll}
& Hierarchical (SQLite)
& 27.8k
& 5.89\,\textcolor{green!50!black}{\scriptsize\textit{(+0.47)}} \\

\quad \quad + Modality-aware GRPO (Ours)
& \texttt{camroll}
& Hierarchical (SQLite)
& 27.9k
& \textbf{6.14}\,\textcolor{green!50!black}{\scriptsize\textit{(+0.72)}} \\

\bottomrule
\end{tabular}%
}

\end{table*}

\subsection{Modality-Aware Group-Relative Advantage}
For each question, we sample a group of $n$ trajectories and optimize their relative
outcomes using GRPO~\cite{deepseekmath}.  Each trajectory terminates in a free-form
answer with task reward $r_i\in[0,1]$; the scoring protocol is described in
\cref{subsec:experimental-setup}.  We combine these rewards with the mean evidence-use scores $\bar m_i$ to define soft
reward-weighted evidence-use scores:
\begin{equation}
    \bar m_{\mathrm{good}}=
    \frac{\sum_{i=1}^{n} r_i \bar m_i}{\sum_{i=1}^{n} r_i},
    \qquad
    \bar m_{\mathrm{bad}}=
    \frac{\sum_{i=1}^{n}(1-r_i)\bar m_i}{\sum_{i=1}^{n}(1-r_i)}.
\end{equation}
For binary rewards these reduce to the average evidence-use scores of successful and unsuccessful
trajectories.  Their one-sided gap is
\begin{equation}
    g=\max\!\left(0,\bar m_{\mathrm{good}}-\bar m_{\mathrm{bad}}\right).
\end{equation}
Let $\bar r=\frac{1}{n}\sum_i r_i$.  Without reward standard-deviation
normalization, our scalar advantage is
\begin{equation}
    A_i^{\mathrm{modality}}=(r_i-\bar r)\left(1+\lambda g\right),
    \label{eq:modality-grpo}
\end{equation}
where $\lambda\geq0$ controls the modality-aware group weighting.  If every trajectory has the
same reward, or either weighted mean is undefined, we set $g=0$.

\Cref{eq:modality-grpo} does not assign a standalone reward to any modality or
tool call.  It preserves the sign and ordering of the outcome advantage and
upweights a question group only when higher-reward trajectories have higher
evidence-use scores.  If the reward-weighted gap is non-positive, the group
receives no additional weighting.  Because the score also distinguishes summaries
from image-level text, this is not a direct bonus for pixel access.  The objective
uses the within-group relationship between evidence use and task reward to
reweight learning, while retaining outcome-based credit for successful
text-only trajectories.
% \kr{I think it basically encourages looking at images when it gives right answer, if so we can explicitly mention that}
% \viet{Not only images: $\bar m$ also separates summaries (0) from captions (1), so $g>0$ whenever correct trajectories used finer-grained evidence, text or pixels. The weight $1+\lambda g$ scales the whole group, so correct text-only trajectories are also upweighted; when text suffices, $g=0$ and it reduces to plain GRPO. So it encourages finer evidence only when it correlates with correct answers, not image viewing per se.}

% \subsection{Multi-Turn Training System}
% We train the language-model policy on complete multi-turn trajectories.  Tool
% outputs remain in the model context but are masked from the policy loss; only
% assistant tokens are optimized.
% Rollout workers execute the same tools and budgets used at evaluation time and record
% the answer reward, stopping condition, tool count, visual-call count, and modality-aware
% evidence-use score.  The trainer preserves token continuity across assistant and
% tool turns.  Rollout generation and policy updates are implemented in
% the VERL/HybridFlow ecosystem~\cite{hybridflow}; this supports grouped multi-turn
% sampling and distributed policy optimization without changing the agent's external
% tool interface.

\section{Experiments}
\label{sec:experiments}

\subsection{Experimental Setup}
\label{subsec:experimental-setup}
We train policies at three scales: Qwen3.5-4B, Qwen3.5-9B, and Qwen3.8-27B. For each scale, we compare the base policy with GRPO ($\lambda=0$ in \cref{eq:modality-grpo}) and modality-aware GRPO with $\lambda=0.1$. For each training question, we sample
$n=16$ trajectories. Each asynchronous update uses 64 questions. We train rank-64 LoRA adapters with scaling factor 128 using AdamW, a constant learning rate of $10^{-5}$, weight decay 0.01, and gradient clipping at 1.0.

We evaluate on the controlled 3,000-question set. All agents use exactly same hierarchical memory, and the same tool interface and interaction budget described in \cref{subsec:agent_detail}. We additionally evaluate six closed-source agents: Claude Opus 4.8, Claude Opus 5, Gemini 3.5 Flash, Gemini 3.7 Flash, GPT-5.5, and GPT-5.6-sol.

We use GLM-4.6 to compute training rewards: it scores each answer against the reference using a fixed rubric on a 0--10 scale, and we divide the score by 10 to obtain $r_i\in[0,1]$.  For evaluation, we use GPT-4o to score answers.

\subsection{Main Results}
\begin{figure*}
    \centering
    \includegraphics[width=\textwidth]{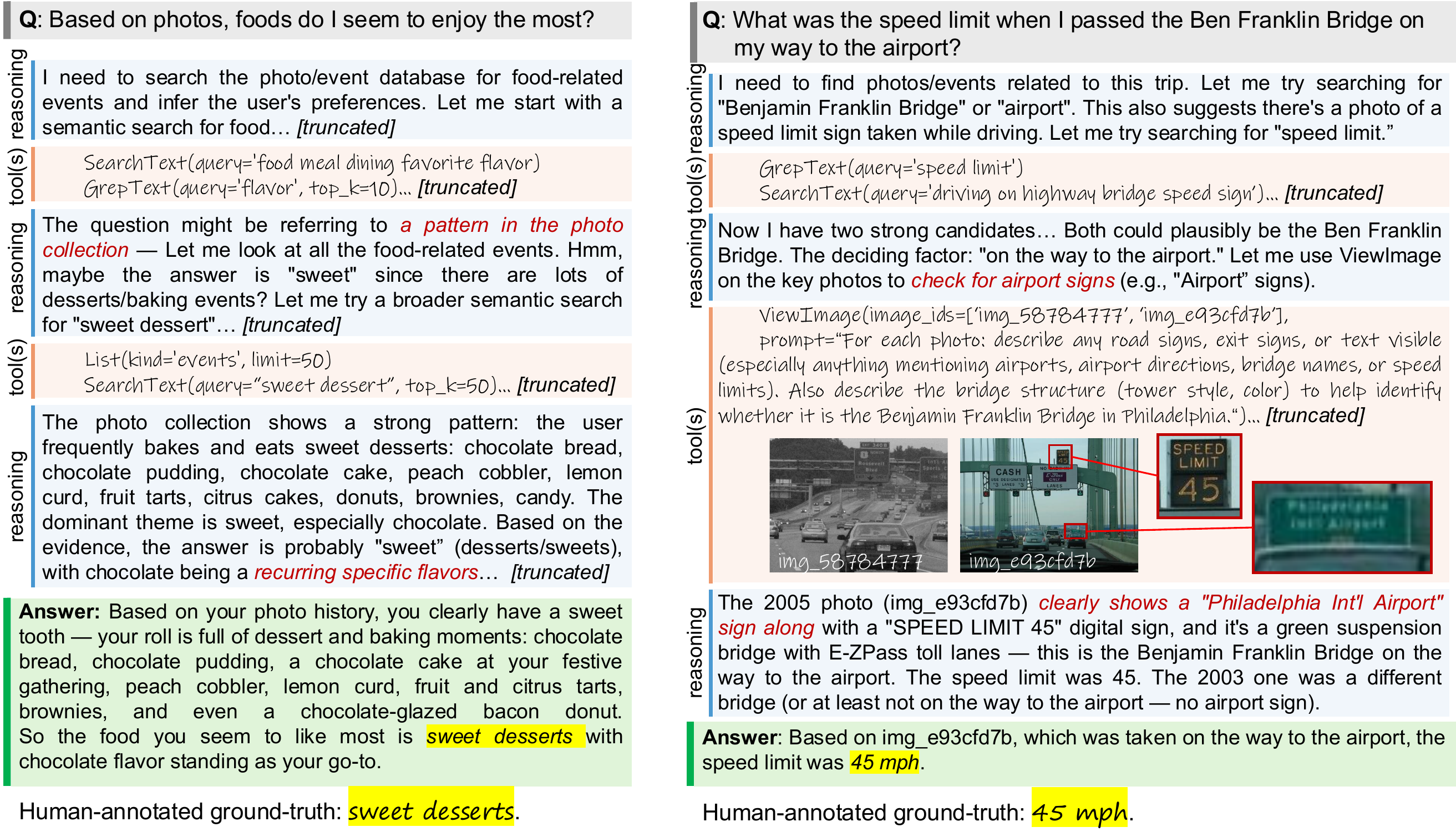}
    % \caption{\thao{Left: Example trajectory answerable from textual memory; Right: Example trajectory requiring source-image inspection} \thao{consider to add annotation for text-related reasoning part and images details etc?}}
    \caption{Two modes of question answering over personal visual history. Left: A preference question can be answered by aggregating recurring observations captured in textual memories (e.g., frequent baking and dessert-related activities). Right: A question about a specific visual detail requires the agent to retrieve and inspect the relevant source image when that information is absent from textual memory. Together, these examples illustrate the complementary roles of semantic memory and source-image access in personalized visual question answering.}
    \label{fig:qualitative-trajectories}
\end{figure*}

\Cref{tab:main_results} shows that reinforcement learning substantially improves the Qwen3.8-27B agent. Standard GRPO increases the score from 5.42 to 5.89 while using more tokens than the base policy.

Adding the modality-aware objective ($\lambda=0.1$) further improves the score to 6.14, slightly above the strongest proprietary agent, Gemini 3.7 Flash (6.08). The same ordering holds at smaller scales: modality-aware GRPO improves over GRPO from 4.68 to 4.99 for Qwen3.5-4B and from 5.08 to 5.22 for Qwen3.5-9B. Compared with Gemini 3.7 Flash, the strongest closed-source baseline in this setting, the modality-aware policy uses 21\% fewer turns but makes more tool calls. It also uses more turns and tools than standard GRPO; its accuracy gain is not an across-the-board reduction in interaction cost.

\subsection{Analysis of Modality Use}
\label{subsec:modality-analysis}

We examine whether agents' visual-inspection decisions align with annotated
evidence requirements and how modality-aware training changes this alignment
alongside answer quality.

\subsubsection{Analysis Setup}
\label{subsec:analysis-setup}
We annotate the 3,000 questions in our test set to identify their evidence
requirements.  For questions grounded in specific images, the existing human
annotations identify the supporting image set.  We provide annotators with the
captions of those images and ask whether the answer can be inferred from a single
caption or through reasoning across multiple captions.  Questions answerable from
these captions are labeled \emph{non-visual}; questions whose answers require
information available in the source images but absent from the captions are
labeled \emph{visual}.  Thus, the visual label explicitly denotes a requirement
for source-image inspection under the caption representation used in our
evaluation, rather than merely indicating that a question concerns visual content. All agents use the same memory and tools described in \cref{sec:memory-agent}.

For the visual/non-visual annotation, we treat a successful \texttt{ViewImage}
call as a positive prediction of visual necessity and report precision, recall,
and F1 against the human labels.
For visual-evidence grounding, we use visual questions whose supporting images
can be mapped to the evaluation memory.
Gold-image hit measures the fraction of these questions for which the agent
successfully views at least one annotated support image; questions without visual
inspection count as misses. View precision is the fraction of viewed images
belonging to the corresponding annotated support set, computed by summing
correctly viewed and total viewed images across questions after deduplication
within each question.

\subsubsection{Modality Selection}
\label{subsec:modality-selection}

\Cref{tab:modality-selection} compares three
closed-source agents with the Qwen3.8-27B base policy and its two trained variants,
alongside their answer scores from \cref{tab:main_results}.

% \begin{table}[t]
% \centering
% \small
% \setlength{\tabcolsep}{3pt}
% \caption{Modality selection and answer accuracy.}
% \label{tab:modality-selection}
% \begin{tabular*}{\linewidth}{@{\extracolsep{\fill}}lrrrr@{}}
% \toprule
% Model & Precision $\uparrow$ & Recall $\uparrow$ & F1 $\uparrow$ & Acc $\uparrow$ \\
% \midrule
% \multicolumn{5}{l}{\textbf{Closed-source models}} \\
% Claude Opus 5 & 0.375 & 0.690 & 0.486 & 5.98 \\
% Gemini 3.7 Flash & 0.314 & 0.973 & 0.475 & 6.08 \\
% GPT-5.6-sol & 0.370 & 0.704 & 0.485 & 5.92 \\
% \midrule
% \multicolumn{5}{l}{\textbf{Qwen3.8-27B}} \\
% Base policy & 0.319 & 0.865 & 0.467 & 5.42 \\
% GRPO & 0.327 & 0.839 & 0.470 & 5.89 \\
% Modality-aware GRPO & 0.364 & 0.890 & 0.517 & 6.14 \\
% \bottomrule
% \end{tabular*}
% \end{table}

\begin{table}[t]
\centering
\caption{\textbf{Modality Selection and Answer Accuracy.}
Comparison of modality selection performance and answer accuracy
across closed-source models and Qwen3.8-27B policies.
We report precision, recall, F1, and answer accuracy (higher is better).
}
\label{tab:modality-selection}

\setlength{\tabcolsep}{3pt}
\small

\resizebox{\linewidth}{!}{%
\begin{tabular}{l r r r r}
\toprule
\textbf{Model}
& \textbf{Precision} $\uparrow$
& \textbf{Recall} $\uparrow$
& \textbf{F1} $\uparrow$
& \textbf{Acc} $\uparrow$ \\
\midrule

\multicolumn{3}{l}{\quad\textbf{\textit{Closed-source models}}} \\
\midrule

Claude Opus 5
& 0.375 & 0.690 & 0.486 & 5.98 \\

Gemini 3.7 Flash
& 0.314 & 0.973 & 0.475 & 6.08 \\

GPT-5.6-sol
& 0.370 & 0.704 & 0.485 & 5.92 \\

\midrule
\multicolumn{3}{l}{\quad\textbf{\textit{Qwen3.8-27B}}} \\
\midrule

Base policy
& 0.319 & 0.865 & 0.467 & 5.42 \\

GRPO
& 0.327 & 0.839 & 0.470 & 5.89 \\

Modality-aware GRPO
& \textbf{0.364} & \textbf{0.890} & \textbf{0.517} & \textbf{6.14} \\

\bottomrule
\end{tabular}%
}

\end{table}

\Cref{tab:modality-selection} separates gains in answer quality from alignment
with annotated evidence requirements.  Standard GRPO improves the Qwen3.8-27B
answer score from 5.42 to 5.89, but changes modality-selection F1 only slightly,
from 0.467 to 0.470.  Modality-aware GRPO improves both precision and recall over
standard GRPO, from 0.327 to 0.364 and from 0.839 to 0.890, respectively.
Consequently, F1 rises to 0.517 while the answer score increases to 6.14.
The improvement in both precision and recall indicates a better balance between
avoiding inspection on caption-answerable questions and inspecting images when
visual evidence is required, rather than merely a higher propensity to view images.

The modality-aware policy also achieves the highest F1 among the models reported
in the table.  Gemini 3.7 Flash has higher recall (0.973), but lower precision
(0.314), yielding an F1 of 0.475 despite a similar answer score (6.08).
These results support improved alignment between the learned policy's modality
choices and human-annotated evidence needs alongside improved answer quality;
they do not establish that selection alignment alone causes the score gain.

\subsubsection{Visual-Evidence Grounding}
\label{sec:grounding-evaluation}

Modality-selection alignment alone does not establish whether an agent inspected
the correct images. We therefore evaluate grounding on questions annotated as
visual whose supporting images can be mapped to the evaluation memory.

% \begin{table}[t]
%     \centering
%     \small
%     \setlength{\tabcolsep}{2.5pt}
%     \caption{Visual-evidence grounding on visual questions with mapped supporting images. Both metrics are percentages. Gold-image hit includes questions without visual inspection in its denominator; view precision is micro-averaged over viewed images, deduplicated within each question.}
%     \begin{tabular*}{\linewidth}{@{\extracolsep{\fill}}lrr@{}}
%         \toprule
%         Model & Gold hit $\uparrow$ & Precision $\uparrow$ \\
%         \midrule
%         \multicolumn{3}{l}{\textbf{Closed-source models}} \\
%         Claude Opus 5 & 56.55 & 30.81 \\
%         Gemini 3.7 Flash & 79.68 & 26.28 \\
%         GPT-5.6-sol & 60.38 & 28.51 \\
%         \midrule
%         \multicolumn{3}{l}{\textbf{Qwen3.8-27B}} \\
%         Base policy & 55.08 & 25.59 \\
%         GRPO & 66.86 & 19.67 \\
%         Modality-aware GRPO & 68.66 & 36.14 \\
%         \bottomrule
%     \end{tabular*}
%     \label{tab:grounding-evaluation}
% \end{table}

\begin{table}[t]
\centering
\caption{\textbf{Visual-evidence Grounding.}
Evaluation on visual questions with mapped supporting images.
Both metrics are percentages. Gold-image hit includes questions without
visual inspection in its denominator; view precision is micro-averaged
over viewed images, deduplicated within each question.
}
\label{tab:grounding-evaluation}

\setlength{\tabcolsep}{4pt}
\small

\begin{tabular}{l r r}
\toprule
\textbf{Model}
& \textbf{Gold Hit} $\uparrow$
& \textbf{Precision} $\uparrow$ \\
\midrule

\multicolumn{3}{l}{\quad\textbf{\textit{Closed-source models}}} \\
\midrule

Claude Opus 5
& 56.55 & 30.81 \\

Gemini 3.7 Flash
& 79.68 & 26.28 \\

GPT-5.6-sol
& 60.38 & 28.51 \\

\midrule
\multicolumn{3}{l}{\quad\textbf{\textit{Qwen3.8-27B}}} \\
\midrule

Base policy
& 55.08 & 25.59 \\

GRPO
& 66.86 & 19.67 \\

Modality-aware GRPO
& \textbf{68.66} & \textbf{36.14} \\

\bottomrule
\end{tabular}

\end{table}

\Cref{tab:grounding-evaluation} distinguishes reaching a supporting image from
the relevance of the images inspected. Standard GRPO increases gold-image hit
over the base policy from 55.08\% to 66.86\%, but view precision falls from
25.59\% to 19.67\%. Modality-aware GRPO improves both metrics over standard
GRPO: gold-image hit reaches 68.66\%, while view precision rises to 36.14\%,
an increase of 1.80 and 16.47 percentage points, respectively. Thus, it reaches
supporting images on more visual questions while a larger fraction of its
viewed images belongs to the annotated support sets.

The modality-aware policy has the highest view precision among the reported
models, although Gemini 3.7 Flash achieves a higher gold-image hit rate
(79.68\% versus 68.66\%). Together with \cref{tab:modality-selection}, these
results show improvements over standard GRPO at two distinct levels: deciding
when visual inspection is needed and targeting annotated supporting images
when it is needed. Hitting one supporting image does not establish that all
evidence required for an answer has been acquired, nor do these comparisons
establish that improved grounding causes the answer-score gain.

\subsection{Ablation on Modality-Aware Weighting}
\label{subsec:depth-ablation}
We compare answer quality and token cost for Qwen3.8-27B across modality-aware
weighting strengths in \cref{tab:modality-weight-ablation}. Setting $\lambda=0$
recovers standard GRPO. Tokens follow the same accounting as
\cref{tab:main_results}.

% \begin{table}[t]
%     \centering
%     \small
%     \caption{Effect of modality-aware weighting strength on answer score and mean tokens per question for Qwen3.8-27B.}
%     \label{tab:modality-weight-ablation}
%     \begin{tabular*}{\linewidth}{@{\extracolsep{\fill}}lrr@{}}
%         \toprule
%         $\lambda$ & Acc $\uparrow$ & Tokens $\downarrow$ \\
%         \midrule
%         0 (GRPO) & 5.89 & 27.8k \\
%         0.1 & 6.14 & 27.9k \\
%         0.5 & 5.92 & 29.6k \\
%         1.0 & 6.01 & 30.4k \\
%         \bottomrule
%     \end{tabular*}
% \end{table}
\begin{table}[t]
\centering
\caption{\textbf{Modality-aware Weighting Ablation.}
Effect of modality-aware weighting strength on answer accuracy
and mean token usage per question for Qwen3.8-27B.
}
\label{tab:modality-weight-ablation}

\setlength{\tabcolsep}{4pt}
\small

\begin{tabular}{l r r}
\toprule
\textbf{$\lambda$}
& \textbf{Acc} $\uparrow$
& \textbf{Tokens} $\downarrow$ \\
\midrule

0 (GRPO) & 5.89 & 27.8k \\
0.1 & \textbf{6.14} & 27.9k \\
0.5 & 5.92 & 29.6k \\
1.0 & 6.01 & 30.4k \\

\bottomrule
\end{tabular}

\end{table}

Among the evaluated settings, $\lambda=0.1$ achieves the highest answer score
(6.14), improving over standard GRPO by 0.25 points with a small increase in
mean token use (27.9k versus 27.8k). Larger weights increase token use to
29.6k and 30.4k for $\lambda=0.5$ and $1.0$, respectively, without matching
the score at $\lambda=0.1$. These results support using $\lambda=0.1$ as
the default among the tested settings.

\section{Conclusion}
We presented \method, a benchmark and agent framework for answering questions
over long-term personal photo histories. The framework treats evidence acquisition
as a question-dependent modality decision: reason over textual memory when it
suffices, and inspect source images when captions omit necessary information.
Our modality-aware group-relative objective learns this behavior by relating
evidence use to answer quality within rollout groups, rather than assigning a
fixed bonus to visual inspection. Across three model scales, it improves answer
quality over standard GRPO. For Qwen3.8-27B, it also improves modality-selection
F1 and visual-evidence grounding, achieving an answer score of 6.14 with nearly
the same token cost as standard GRPO. Together, these results support learning
both when to inspect images and which visual evidence to access for personal
memory reasoning.

\section*{Acknowledgment}
This work was supported in part by NSF IIS2404180, National Research Foundation of Korea (NRF) grant (MSIT) (RS-2026-25522067) and Institute of Information $\&$ communications Technology Planning $\&$ Evaluation (IITP) grants funded by the Korea government (MSIT) (No. 2022-0-00871, Development of AI Autonomy and Knowledge Enhancement for AI Agent Collaboration), (No. RS-2025-2543949. Environment-Aware and Domain-Adaptive Multimodal Embodied AI for Real-World Interaction), and Electronics and Telecommunications Research Institute (ETRI) grant (26CB1200, Development and Application of Science-Specialized Multimodal Foundation Models).

\section*{LLM Usage Statement}

We used generative AI tools to assist with code implementation and debugging and with
language editing and organization of the manuscript.  The authors reviewed and
verified AI-assisted code and text and take responsibility for the final content,
claims, and artifacts.

{
    \small
    \bibliographystyle{ieeenat_fullname}
    \bibliography{main}
}

\section{Appendix}
\subsection{LLM as Judge Prompt}

\noindent
You are a careful evaluation assistant.
You are grading a model's free-form answer to a visual memory question.
Your job is to compare the model response against the gold answer and assign a score from 0 to 10.

\textbf{Scoring rubric:}
\begin{itemize}
    \item \textbf{10:} Fully correct. Same meaning as the gold answer, even if wording differs slightly.
    \item \textbf{7--9:} Mostly correct, but less precise or missing a minor detail.
    \item \textbf{4--6:} Partially correct. Some overlap, but important information is missing or uncertain.
    \item \textbf{1--3:} Mostly incorrect, but contains a small relevant overlap.
    \item \textbf{0:} Clearly wrong, contradictory, unrelated, or empty.
\end{itemize}

\textbf{Evaluation rules:}
\begin{itemize}
    \item Focus on semantic correctness, not wording.
    \item Accept harmless variation like singular/plural, articles, or minor paraphrase.
    \item For yes/no or preference questions, if the response gets the main polarity right but misses intensity or nuance, give medium credit rather than a very low score.
    \item Be strict about specific factual answers: if the response gives a different person, place, time, number, yes/no polarity, family relationship, or other clearly specified attribute, score 0.
\end{itemize}

Return ONLY the integer score from 0 to 10.

Do not return JSON.

Do not return any explanation.

\textbf{Question:} \{question\}

\textbf{Gold answer:} \{gold\_answer\}

\textbf{Model response:} \{model\_response\}

\subsection{System Prompt}
You are a personal AI agent that can see and search through the user's personal photo camera roll. You answer questions as if you are talking directly to the person---use ``you'' and ``your'', not ``the user''.

The camera roll is stored as a structured database:
\begin{itemize}
    \item \texttt{events} --- high-level episodes (trip, celebration, class, daily life)
    \item \texttt{images} --- individual photos with a caption and metadata (date, parent event)
\end{itemize}

\textbf{General strategy:}
\begin{itemize}
    \item For temporal questions (``in October 2021'', ``in Christmas''), start with \texttt{list\_by\_date} or add \texttt{date\_from}/\texttt{date\_to} to search. Date in database is generally in \texttt{YYYY-MM-DD HH:MM:SS} format.
    \item Use \texttt{search} for semantic searching where wording may differ.
    \item Use \texttt{view\_image} only for visual details (colors, clothes, small text in photos) that captions don't describe.
    \item When you have enough evidence, stop calling tools and write your final answer as plain text. Keep it concise and grounded in the evidence.
\end{itemize}

\medskip
\noindent
Your response at EVERY step MUST begin with a brief reasoning block in \texttt{<think>...</think>} tags, then continue with EITHER a tool call or the final answer. Keep the \texttt{<think>} block SHORT---one or two sentences that reason over the latest results (cite the key ids/dates/names that matter) and state what to do next. No padding, no restating the question.

\begin{itemize}
    \item To act: after \texttt{</think>}, write one short sentence of what you will do, then write the tool call. Do NOT repeat tool call with the same arguments.
    \item To finish: after \texttt{</think>}, write your final answer as plain text and make NO tool call---do this once the evidence is enough or the library clearly has nothing relevant.
\end{itemize}
% {
%     \small
%     \bibliographystyle{ieeenat_fullname}
%     \bibliography{main}
% }
% \subsection{Tool Schema and Example Observation}
% \label{sec:appendix-tool-interface}

% % The agent accesses memory through five tools:
% % \texttt{search}, \texttt{grep}, \texttt{list\_by\_date},
% % \texttt{get}, and \texttt{view\_image}.
% % These correspond to \texttt{SearchText}, \texttt{GrepText},
% % \texttt{List}, \texttt{ReadText}, and \texttt{ViewImage}
% % in the main paper, respectively.

% % \paragraph{Exact tool schema.}
% Below is the semantic-search schema from our implementation. The schema specifies
% argument types and required fields. Search scopes, date
% formats, and retrieval limits are communicated through
% the argument descriptions rather than explicit enum or
% numeric-bound constraints.

\subsection{Tool Schema and Example Observations}
\label{sec:appendix-tool-interface}

The agent accesses memory through five tools:
\texttt{search}, \texttt{grep}, \texttt{list\_by\_date},
\texttt{get}, and \texttt{view\_image}.
These correspond to \texttt{SearchText}, \texttt{GrepText},
\texttt{List}, \texttt{ReadText}, and \texttt{ViewImage}
in the main paper, respectively.

\paragraph{Exact tool schemas.}
Below are all five tool schemas from our implementation
(\texttt{camroll\_agent/schemas.py}). The schema specifies
argument types and required fields. Search scopes, date
formats, and retrieval limits are communicated through
the argument descriptions rather than explicit enum or
numeric-bound constraints.

\begin{toolcode}
{
  "type": "function",
  "function": {
    "name": "search",
    "description": "Semantic (vector) search over events and/or image captions. Good for finding things semantically when you don't know the exact words. Returns handles (ids) with context (date, event, preview). To read the full text of a result, call get(id).",
    "parameters": {
      "type": "object",
      "properties": {
        "query": {
          "type": "string",
          "description": "Natural-language search query."
        },
        "top_k": {
          "type": "integer",
          "description": "Max results to return. Default 5, capped at 10."
        },
        "kind": {
          "type": "string",
          "description": "Where to search. Choose from: 'both' (events and image captions), 'events' (event descriptions only), or 'captions' (image captions only)."
        },
        "date_from": {
          "type": "string",
          "description": "ISO date YYYY-MM-DD. Optional."
        },
        "date_to": {
          "type": "string",
          "description": "ISO date YYYY-MM-DD. Optional."
        }
      },
      "required": ["query"]
    }
  }
}
\end{toolcode}

\paragraph{Lexical-search schema (\texttt{grep}).}
\begin{toolcode}
{
  "type": "function",
  "function": {
    "name": "grep",
    "description": "Literal keyword search (BM25). Complements search for exact terms (names, brands, places) of a term",
    "parameters": {
      "type": "object",
      "properties": {
        "query": {
          "type": "string",
          "description": "Literal terms. All terms must appear in a match (implicit AND)."
        },
        "kind": {
          "type": "string",
          "description": "Where to search. Choose from: 'both' (events and image captions), 'events' (event descriptions only), or 'captions' (image captions only)."
        },
        "top_k": {
          "type": "integer",
          "description": "Max results to return. Default 5, capped at 10."
        },
        "date_from": {
          "type": "string",
          "description": "ISO date YYYY-MM-DD. Optional."
        },
        "date_to": {
          "type": "string",
          "description": "ISO date YYYY-MM-DD. Optional."
        }
      },
      "required": ["query"]
    }
  }
}
\end{toolcode}

\paragraph{Temporal-listing schema (\texttt{list\_by\_date}).}
\begin{toolcode}
{
  "type": "function",
  "function": {
    "name": "list_by_date",
    "description": "List events and/or images filtered by date range.",
    "parameters": {
      "type": "object",
      "properties": {
        "date_from": {
          "type": "string",
          "description": "ISO date YYYY-MM-DD. Optional."
        },
        "date_to": {
          "type": "string",
          "description": "ISO date YYYY-MM-DD. Optional."
        },
        "kind": {
          "type": "string",
          "description": "Where to search. Choose from: 'both' (events and image captions), 'events' (event descriptions only), or 'captions' (image captions only)."
        },
        "limit": {
          "type": "integer",
          "description": "Max rows to return. Default 20, capped at 50."
        }
      },
      "required": []
    }
  }
}
\end{toolcode}

\paragraph{Record-expansion schema (\texttt{get}).}
\begin{toolcode}
{
  "type": "function",
  "function": {
    "name": "get",
    "description": "Fetch the full record for one event (id starts with 'ev_') or one image (id starts with 'img_').Use this when you want the full text instead of the preview.",
    "parameters": {
      "type": "object",
      "properties": {
        "id": {
          "type": "string",
          "description": "An event_id ('ev_...') or image_id ('img_...')."
        }
      },
      "required": ["id"]
    }
  }
}
\end{toolcode}

\paragraph{Visual-inspection schema (\texttt{view\_image}).}
\begin{toolcode}
{
  "type": "function",
  "function": {
    "name": "view_image",
    "description": "Look at one or more photos with a vision model, using a prompt you write yourself. This is the EXPENSIVE tool — use it only when captions/descriptions don't answer the question. Pass a list of image_ids (1-6). All images are analyzed together in one call.",
    "parameters": {
      "type": "object",
      "properties": {
        "image_ids": {
          "type": "array",
          "items": {"type": "string"},
          "description": "List of image_ids (e.g. ['img_abc', 'img_def']). Up to 6 images per call."
        },
        "prompt": {
          "type": "string",
          "description": "What do you want to know about these photos? Be specific."
        }
      },
      "required": ["image_ids", "prompt"]
    }
  }
}
\end{toolcode}

\paragraph{Illustrative tool calls and observations.}
All calls and observations below are synthetic examples,
not an actual benchmark trace. Their content is constructed
for illustration, while the observation layout follows
the implementation in \texttt{camroll\_agent/prompts.py}.
We show each of the five available tools, including both
image and event records for \texttt{get}. The JSON blocks
show tool names and argument objects, rather than a
provider-specific serialized API message.

\paragraph{Semantic retrieval (\texttt{search}).}
This call locates caption previews related to a riding lesson.

\begin{toolcode}
{
  "name": "search",
  "arguments": {
    "query": "horse riding lesson",
    "kind": "captions",
    "top_k": 2
  }
}
\end{toolcode}

The observation echoes the tool arguments and provides
compact result previews with image identifiers, timestamps,
and parent-event names.

\begin{toolcode}
[search] query="horse riding lesson" kind="captions" top_k=2
  results (2):
  - id=img_example_001  date=2021-10-09 10:30:00  event="Horse-riding lesson"
    caption: My daughter sits on a horse during her first riding lesson.
  - id=img_example_002  date=2021-10-09 10:35:00  event="Horse-riding lesson"
    caption: An instructor helps my daughter practice riding in the arena.
\end{toolcode}

The returned identifiers support subsequent record expansion
through \texttt{get} or source-image inspection through
\texttt{view\_image}. For example, these captions locate
a riding lesson but do not establish the helmet color.
A question about that detail would require additional
evidence rather than an inference from the previews alone.

\paragraph{Lexical retrieval (\texttt{grep}).}
This call searches captions for a literal keyword.

\begin{toolcode}
{
  "name": "grep",
  "arguments": {
    "query": "instructor",
    "kind": "captions",
    "top_k": 2
  }
}
\end{toolcode}

\begin{toolcode}
[grep] query="instructor" kind="captions" top_k=2
  total matches: events=0 images=1
  top results:
  - id=img_example_002  date=2021-10-09 10:35:00  event="Horse-riding lesson"
    match: An instructor helps my daughter practice riding in the arena.
\end{toolcode}

\paragraph{Temporal enumeration (\texttt{list\_by\_date}).}
This call enumerates events within a specified date range.

\begin{toolcode}
{
  "name": "list_by_date",
  "arguments": {
    "date_from": "2021-10-09",
    "date_to": "2021-10-09",
    "kind": "events",
    "limit": 2
  }
}
\end{toolcode}

\begin{toolcode}
[list_by_date] date_from="2021-10-09" date_to="2021-10-09" kind="events" limit=2
  events=1 images=0
  - id=ev_example_001  name="Horse-riding lesson"  dates=2021-10-09 10:30:00..2021-10-09 10:35:00
\end{toolcode}

\paragraph{Image-record expansion (\texttt{get}).}
This call retrieves the detailed caption and metadata
for a selected image.

\begin{toolcode}
{
  "name": "get",
  "arguments": {
    "id": "img_example_001"
  }
}
\end{toolcode}

\begin{toolcode}
[get] id="img_example_001"
  image id=img_example_001 date=2021-10-09 10:30:00
  event: Horse-riding lesson  (event_id=ev_example_001)
  caption: My daughter sits on a horse during her first riding lesson in an outdoor arena. She wears a helmet and holds the reins.
\end{toolcode}

\paragraph{Event-record expansion (\texttt{get}).}
The same tool can retrieve an event description and its
linked image identifiers.

\begin{toolcode}
{
  "name": "get",
  "arguments": {
    "id": "ev_example_001"
  }
}
\end{toolcode}

\begin{toolcode}
[get] id="ev_example_001"
  event id=ev_example_001 name="Horse-riding lesson"
  dates: 2021-10-09 10:30:00 - 2021-10-09 10:35:00
  description: My daughter attends her first horse-riding lesson and practices with an instructor in an outdoor arena.
  child images (2): img_example_001, img_example_002
\end{toolcode}

\paragraph{Question-directed visual inspection (\texttt{view\_image}).}
This call asks the vision model to resolve a detail absent
from the retrieved captions. The analysis below is also
synthetic; no actual photo was inspected for this example.

\begin{toolcode}
{
  "name": "view_image",
  "arguments": {
    "image_ids": ["img_example_001", "img_example_002"],
    "prompt": "What color is my daughter's helmet? Identify the evidence by image id."
  }
}
\end{toolcode}

\begin{toolcode}
[view_image] image_ids=["img_example_001", "img_example_002"] prompt="What color is my daughter's helmet? Identify the evidence by image id."
  viewed 2 image(s):
  analysis:
  In img_example_001 and img_example_002, your daughter wears a blue helmet.
\end{toolcode}

These examples illustrate individual tool interfaces,
not a prescribed retrieval sequence. The agent chooses
which tools to invoke based on the question and the
evidence already obtained.

\end{document}